\documentclass[10pt,twocolumn,letterpaper]{article}

\usepackage[pagenumbers]{cvpr} % To force page numbers, e.g. for an arXiv version

\definecolor{xinpurple}{RGB}{128,0,200}

\usepackage{booktabs}
\usepackage{multirow}
\usepackage{makecell}
\usepackage{etoc}
\usepackage{url}
\definecolor{cvprblue}{rgb}{0.21,0.49,0.74}
\usepackage[pagebackref,breaklinks,colorlinks,allcolors=cvprblue]{hyperref}

\def\confName{CVPR}
\def\confYear{2027}

\title{DeepSeg Human-Curated PDAC (DHCP): A Human-Curated Benchmark Dataset for Image Segmentation Tasks}

\author{%
Xin Xing$^{\dagger}$ \quad%
William Gasper$^{\ddagger}$ \quad%
Zhikai Chi$^{\ddagger}$\\
Megan B.~Wachsmann$^{\ddagger}$ \quad%
Matteo Ligorio$^{\ddagger}$ \quad%
Dario Ghersi$^{\ddagger}$\\[4pt]
{\normalsize $^{\dagger}$University of Nebraska Omaha \quad%
$^{\ddagger}$University of Texas Southwestern Medical Center}%
}

\begin{document}
\maketitle
\etocdepthtag.toc{main} 
\begin{abstract}
Digital pathology has the potential to transform clinical practice by enabling quantitative, reproducible characterization of tissue architecture from hematoxylin and eosin (H\&E) stained whole-slide images (WSIs). However, progress in semantic segmentation---a key step for many downstream analyses---has been limited by the scarcity of large, densely annotated, and expertly curated datasets. This limitation is particularly acute in pancreatic ductal adenocarcinoma (PDAC), a highly lethal cancer type where accurate characterization of tumor architecture is critical for understanding disease progression and informing clinical workflows and decision-making. We introduce \textbf{DeepSeg Human-Curated PDAC (DHCP)}, the first large-scale, multi-class, expert-curated segmentation dataset for PDAC histology. DHCP comprises 223 WSIs from 168 patients, drawn from the publicly available CPTAC-PDA cohort and a neoadjuvant-treated cohort,  and is released as $75{,}519$ non-overlapping $1024\times1024$ tiles with pixel-level labels for tumor, artery, vessel, nerve, and additional tissue classes, totaling $144{,}474$ annotated structures. To enable exhaustive annotation at WSI scale, we developed a human-in-the-loop pipeline that combines automated segmentation with expert-guided refinement. Using DHCP, we benchmark a representative set of segmentation models, including U-Net, DeepLabV3+, SegFormer, and SwinUNet, as well as two foundation models: the medical foundation model MedSAM2, evaluated under both prompt-free and point-prompt settings, and the pathology-specific foundation model PathSegmentor. Upon publication, we will release the dataset, patient-level splits, baseline models, and evaluation code to support research in WSI segmentation and advance computational pathology.

\end{abstract}    
\section{Introduction}
\label{sec:intro}

\begin{figure}[!t]
  \centering
  \includegraphics[width=\columnwidth]{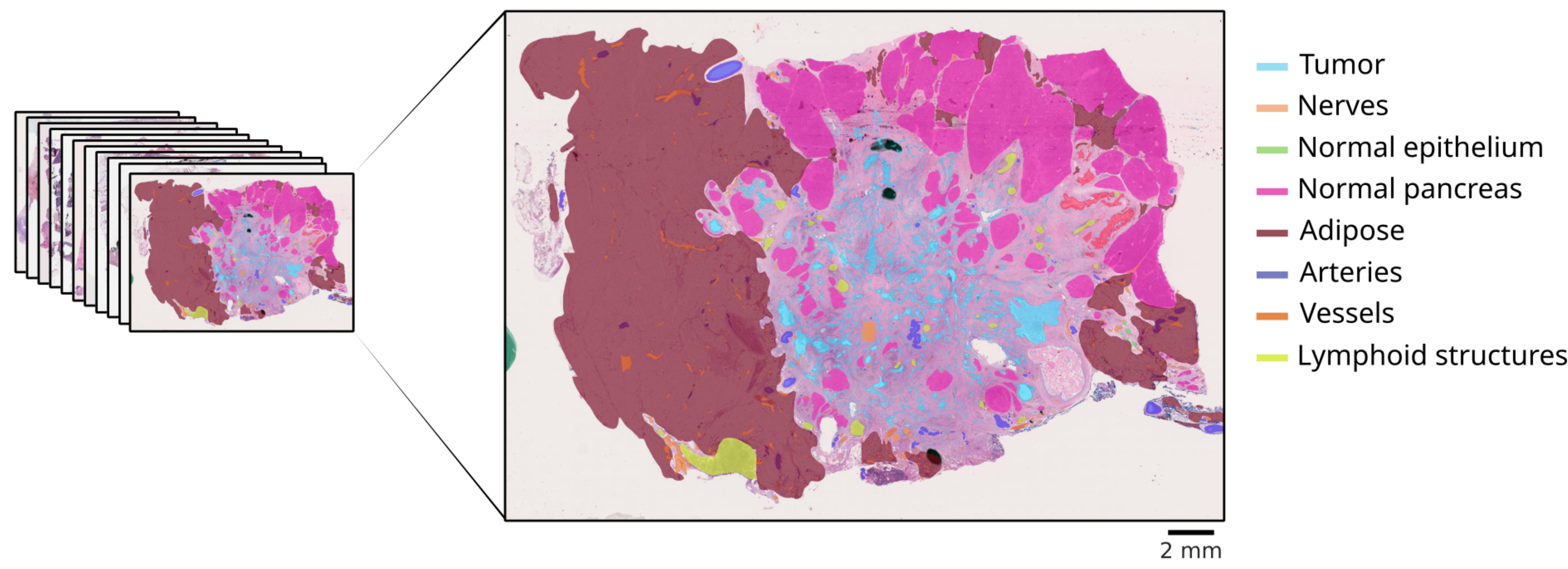}
  \caption{The DHCP dataset, the first and largest publicly available, fully annotated, multi-class whole-slide image segmentation dataset for PDAC, providing fine-grained annotations across multiple structural classes.}
  \label{fig:dataset}
  \vspace{-4mm}
\end{figure}

Advances in machine learning and the growing availability of accelerated computing hardware have driven demand for large-scale computer vision datasets. This demand has been met primarily by collections of images that capture everyday human scenes~\citep{deng2009imagenet,caesar2018cvpr, krizhevsky2009learning,Zhou_2017_CVPR,Cordts_2016_CVPR}. In contrast, comparatively less attention has been devoted to the development of digital pathology data resources. Digital pathology datasets offer significant value for biological discovery, clinical research and decision support, as well as for advancing both general computer vision and machine learning methods and pathology-specific approaches that leverage the unique properties of these images.

A key machine intelligence task in digital pathology is semantic segmentation, which enables the automatic classification of pixels into biologically meaningful categories. Semantic segmentation supports a variety of pathology workflows, including the quantification of cellular and tissue structures, thereby placing pathology on a more quantitative and reproducible footing. 
Segmentation masks can also serve as input for computational approaches that characterize tumor morphology and architecture--key frontier areas in cancer biology research with important implications for disease understanding. Finally, segmentation masks can be used to reconstruct tumor morphology across adjacent slides in a Z-stack~\cite{Kiemen2022CODA}, enabling the creation of 3D tumor models that more accurately capture the spatial organization of the disease.

To support these diverse applications, we have developed the DeepSeg Human-Curated PDAC (DHCP) dataset, a very large collection of exhaustively annotated whole-slide images (WSIs) of pancreatic ductal adenocarcinoma (PDAC) tumor specimens. We selected PDAC because it is one of the most lethal cancer types, with a five-year survival rate below 15\%, mainly due to late-stage diagnosis and aggressive tumor biology~\cite{ACS_Pancreatic_Survival_2026}. Clinical management relies on histopathology evaluation performed on hematoxylin and eosin (H\&E) stained WSIs to assess tumor differentiation, margins, stromal composition, and features of the tumor microenvironment. WSIs represents the state-of-the-art modality for such analysis, capturing gigapixel-resolution images that preserve both cellular detail and global tissue architecture.

An important bottleneck that has so far limited the development of large semantic segmentation datasets in pathology is the highly specialized nature of the domain, which requires expert input. To overcome this challenge, we utilized a human-in-the-loop machine learning approach to develop the dataset. A deep learning semantic segmentation model was first used to generate initial segmentation masks, which were then incorporated into the training dataset following human validation and correction. This integration of expert review by trained annotators ensured both spatial and ontological accuracy, while still leveraging automated annotation whenever possible. To handle the large volume of annotation tasks, we deployed dedicated IT infrastructure and developed tailored project management automation tools. Together, these self-managed resources, extensive automation, and structured workflows enabled us to efficiently support the exhaustive annotation of all H\&E slides.

Our DHCP dataset comprises 144{,}474 segmented structures across eight biologically relevant classes and, to the best of our knowledge, is the largest human-curated structure-level segmentation dataset for PDAC, and
among the largest in digital pathology. Using this resource, we performed a systematic benchmark of multiple
segmentation models on the four clinically prioritized structures (tumor, artery, vessel, and nerve), with all eight annotated classes released to the community. This work makes the following key contributions:
\begin{enumerate}
    \item To the best of our knowledge, DHCP is the first and largest publicly available, fully annotated, multi-class whole-slide image segmentation dataset for PDAC (75,519 image tiles extracted from 223 WSIs of 168 patients). Beyond tumor annotations, DHCP provides comprehensive labels for multiple additional tissue categories, including vessels, arteries, nerves, and other histologically relevant structures, enabling more clinically realistic and fine-grained WSI analysis.
    \item We introduce a human-in-the-loop semantic segmentation framework for whole-slide images that combines expert annotation with iterative model-assisted refinement to accelerate large-scale medical image annotation. 
    \item We establish a comprehensive benchmark by evaluating a diverse set of deep learning segmentation models, including conventional CNN-based architectures, Vision Transformer--based methods, and recent segmentation foundation models, together with cross-cohort generalization experiments enabled by the two-cohort design.
    
\end{enumerate}

\section{Related Work}
\label{sec:related}

\subsection{Digital Pathology Segmentation Datasets}

Segmentation datasets in digital pathology generally fall into two categories: (1) tissue; and (2) nuclei segmentation, each posing distinct challenges and enabling biological insights at different scales. In practice, datasets most suitable for machine learning and benchmarking are predominantly focused on nuclei segmentation. These datasets often provide exhaustive annotations within image tiles, are readily usable for model training, and have supported public challenges~\citep{VermaTransMedIm2021,Amgad_2022,kumar2019multi}. However, they are typically limited to regions of interest rather than whole-slide images (WSIs), as annotating all nuclei in a full WSI is prohibitively labor-intensive. Despite this limitation, datasets such as NuCLS~\citep{Amgad_2022}, MoNuSAC~\citep{VermaTransMedIm2021}, and CoNSeP~\citep{graham2019hover} offer sufficient scale to train high-performing models.

In contrast, existing tissue segmentation datasets have notable limitations: many focus on a single class, lack structure-level granularity, or are restricted to regions of interest or isolated tiles rather than whole-slide images (WSIs)~\citep{bejnordi2017diagnostic,bandi2018detection,sirinukunwattana_gland_2017,lindman2019annotations,amgad_structured_2019,chung_signet_2019}. As a result, relatively few datasets are purpose-built for machine learning benchmarking. The GlaS dataset~\citep{sirinukunwattana_gland_2017}, for example, includes 165 tiles annotated for colon glands, while BACH~\citep{aresta2019bach} provides 400 tiles and 30 WSIs with coarse tissue labels. SegPath~\citep{komura2023restaining}, one of the largest datasets, contains over 150,000 tiles generated via restaining and registration, but produces only binary masks per class and separates cell types into distinct sub-datasets. This design complicates multi-class training, and its reliance on staining limits accurate tissue-level segmentation to certain cell types, with others resembling nuclei-level annotations.

Exhaustive annotation of entire WSIs is feasible, though labor-intensive, and avoids the selection biases inherent to region-of-interest approaches while capturing WSI morphological heterogeneity. This highlights a critical need for large-scale, multi-class tissue segmentation datasets derived from fully annotated WSIs for robust model training and benchmarking. The gap is further emphasized by recent digital pathology foundation models, which largely omit segmentation tasks in their evaluation. For example, Prov-Gigapath~\citep{xu2024whole} and UNI~\citep{chen2024towards} focus primarily on classification benchmarks, with UNI evaluating segmentation only on the limited SegPath dataset.

\subsection{Deep Learning for Medical Image Segmentation} Convolutional neural networks have long dominated medical image segmentation. U-Net~\citep{ronneberger2015unet} introduced a symmetric encoder--decoder design with skip connections that preserve spatial detail across resolutions, and has since spawned a family of variants including U-Net++~\citep{unet++} and nnU-Net~\citep{isensee2021nnu}; the latter remains a \textit{de facto} baseline thanks to its self-configuring training pipeline. Beyond the U-Net lineage, DeepLabV3+~\citep{deeplabv3+} aggregates multi-scale context through atrous spatial pyramid pooling, offering an alternative path to large receptive fields. More recently, attention-based architectures have been adapted to segmentation: SegFormer~\citep{segformer} and Swin-UNet~\citep{swin-unet} replace or augment convolutions with self-attention to model long-range dependencies. Together, these CNN- and transformer-based families form the core of the task-specific baselines included in our benchmark.  \subsection{Foundation Models for Medical Imaging} Foundation models have reshaped natural language processing and general computer vision, and there is growing interest in transferring this paradigm to medical imaging~\citep{gu2024build}. One line of work pre-trains large backbones on heterogeneous modalities such as MRI, CT, and X-ray to improve cross-domain generalization~\citep{sam-med2d}. A complementary direction develops parameter-efficient adaptation methods -- prompt tuning and lightweight fine-tuning -- to specialize a general foundation model with limited clinical data~\citep{cemb}. A third strand investigates zero-shot transfer with prompt augmentation to reduce annotation burden~\cite{deng2025segment}. Of particular relevance to our evaluation are \emph{interactive} segmentation models such as SAM~\citep{sam} and its medical variants MedSAM~\citep{medsam}, SAM-Med2D~\citep{sam-med2d}, and MedSAM2~\citep{ma2025medsam2}, where a user supplies a sparse prompt (a point, box, or coarse mask) and the model returns a region of interest. This setting reflects a realistic human--AI joint diagnosis workflow, in which a clinician issues prompts and inspects or corrects the returned mask. Our benchmark covers both fully-automatic and prompt-driven foundation models in this category, so that the two paradigms can be compared on a common evaluation protocol.
\section{The DHCP Dataset}
\label{sec:dataset}
\subsection{Data Collection}
\begin{figure*}[t]
  \centering
  \includegraphics[width=0.75\textwidth]{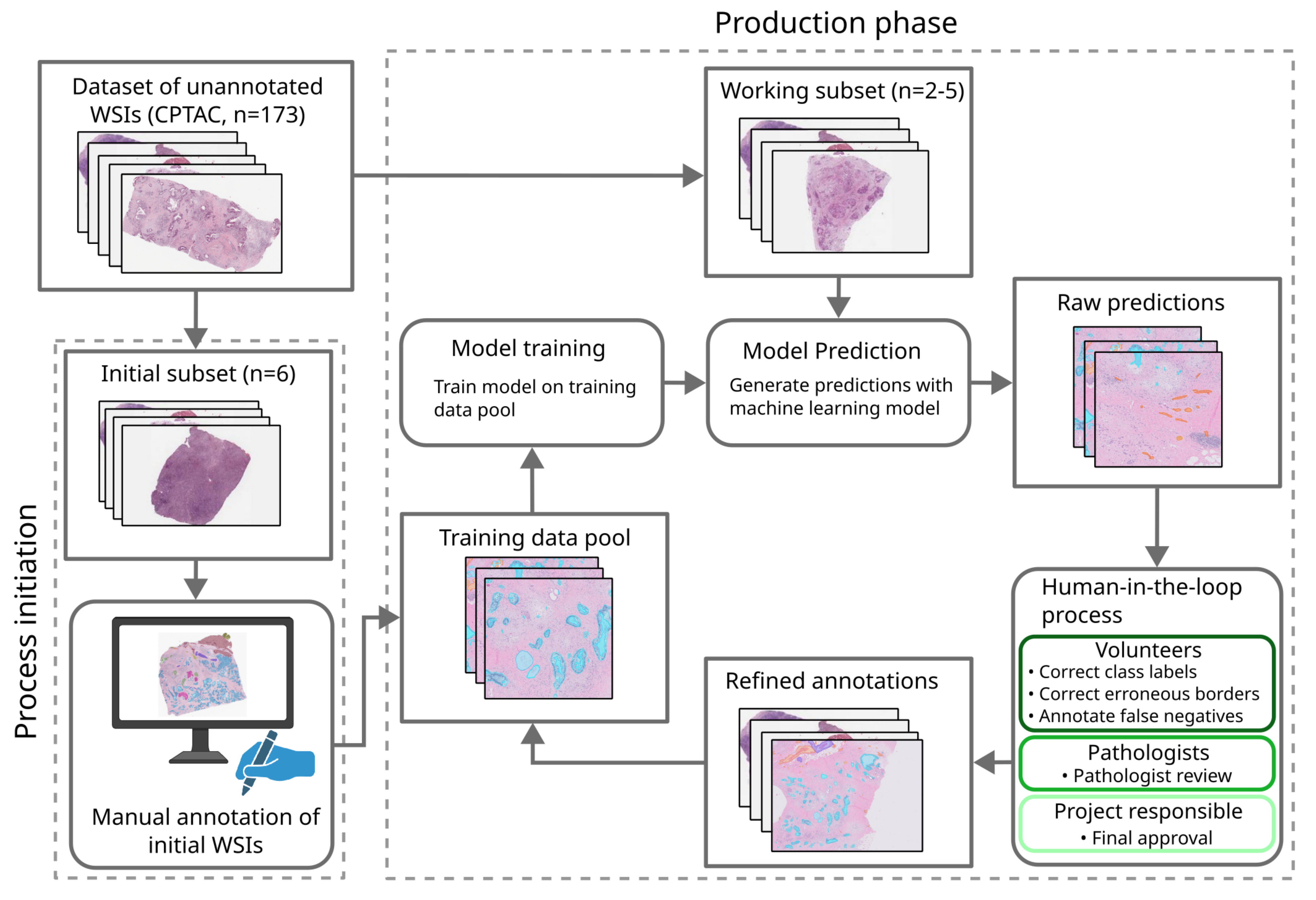}
  \caption{The human-in-the-loop machine learning workflow used to generate DHCP.
  }
  \label{fig:workflow}
  \vspace{-4mm}
\end{figure*}

 We sourced WSIs of PDAC from two cohorts: the treatment-naive, publicly available CPTAC-PDA cohort~\citep{national_cancer_institute_clinical_proteomic_tumor_analysis_consortium_cptac_clinical_2018,clark_cancer_2013} (118 patients; 173 slides) and a neoadjuvant chemotherapy-treated cohort (Cohort~UTSW) comprising 50 slides from 50 patients. Together, the cohorts capture pathological features across distinct clinical scenarios, from untreated tumors (CPTAC-PDA) to chemotherapy-treated tumors (Cohort~UTSW). Cohort~UTSW was collected under IRB approval and fully de-identified; the complete dataset will be released upon publication (Appendix~A).
 
 WSIs were included in the analysis only when histological structures could be confidently delineated and classified. A total of 28 low-quality WSIs were excluded due to extensive tearing, occlusion, retraction artifacts, tissue hypereosinophilia, nuclear hyperchromasia, or other factors that precluded reliable cell- or structure-level classification. An additional four slides were excluded because they consisted entirely of tumor cell sheets. One case was excluded due to insufficient diagnostic confidence from the pathologist, and one core needle biopsy was excluded because of inadequate tissue. After these exclusions, 173 slides with corresponding annotations were retained. Fifty cases from Cohort~UTSW were selected based on the availability of slides and detailed, aggregated clinical metadata. All slides were of sufficient quality and were included in the dataset, with no obvious artifacts or staining issues observed by our pathologists.

\subsection{Human-in-the-loop semantic segmentation of WSIs}
\label{sec:hitl}
To perform semantic segmentation of all WSIs, we implemented a human-in-the-loop framework, starting from six WSIs manually annotated by pathologists and trained annotators. These annotations were then used to train a semantic segmentation model to predict tumor structures. We then adopted an iterative refinement strategy: annotations were generated for a small number of previously unseen slides (typically one to five), after which errors were corrected by pathologists or trained annotators and subsequently validated by a pathologist or the annotation team leader. The corrected annotations were incorporated into the training set, and the model was retrained. All annotations were performed using the CVAT image annotation platform. The final model was capable of predicting boundaries for tumor (tumor structures and tumor lumina),  nerves, arteries, and vessels. In contrast, lower-frequency structures--including lymphoid aggregates (lymph nodes and tertiary lymphoid structures), normal pancreas (beta cells and acinar cells), ductal epithelium (ductal cells and duodenum), adipose tissue, and necrotic regions--were annotated entirely manually.

We applied the following acceptance criteria to WSI annotations: (1) 90\% of definitive tumor pixels--defined as pixels clearly within the boundaries of a tumor structure--are included within a tumor mask; (2) $<$10\% of pixels within a tumor mask correspond to non-tumor tissue; (3) 90\% of individual tumor structures are represented by discrete masks (i.e., a single structure is not split across multiple masks, and distinct structures are not merged into one mask); (4) 90\% of pixels that belong to definitive normal histological structures larger than 8000 $\mu m^2$ are annotated; (5) 90\% of discrete normal histological structures are assigned to separate masks, with the exception of normal pancreas and adipose, which were frequently annotated with regional masks. Although these criteria defined the minimum acceptable standard, our goal was to exceed them, targeting approximately 99\% accuracy on each slide. All slides in the dataset, except those excluded for low quality (see ``Data Collection'' above), were annotated to meet or surpass these thresholds.

Following the initial phase of manual annotation, the role of pathologists shifted primarily to human verification of the segmentation masks and training of the annotators. Annotators were recruited to refine erroneous structure boundaries and were trained through instructional videos, written documentation, and pathology workshops. All tissue classes and boundary refinements were reviewed and validated by pathologists or a project manager who had received extensive training. For segmentation model architectures, we initially used a U-Net architecture~\cite{ronneberger2015unet}. After observing a plateau in performance, we incorporated an InceptionResNetV2 encoder~\cite{szegedy_inception-v4_2016}, and ultimately transitioned to a SegFormer architecture~\cite{segformer}. To generate training data, WSIs were divided into non-overlapping tiles, with corresponding ground-truth segmentation masks created for each tile. During training, we applied a range of data augmentation techniques, including stain augmentation, random rotation, flipping, and zooming. Model-assisted annotation can, in principle, imprint the proposal model's inductive biases on the ground truth. We mitigated this in three ways: all
accepted masks underwent expert review against the original H\&E image rather than against the model output alone; the acceptance criteria were
enforced independently of which model produced the proposal; and the pipeline employed different architectures across stages, so no single model
shaped the final annotations throughout.

\subsection{ML-Ready Dataset Preparation}
\begin{figure*}[t]
  \centering
  \includegraphics[width=0.75\textwidth]{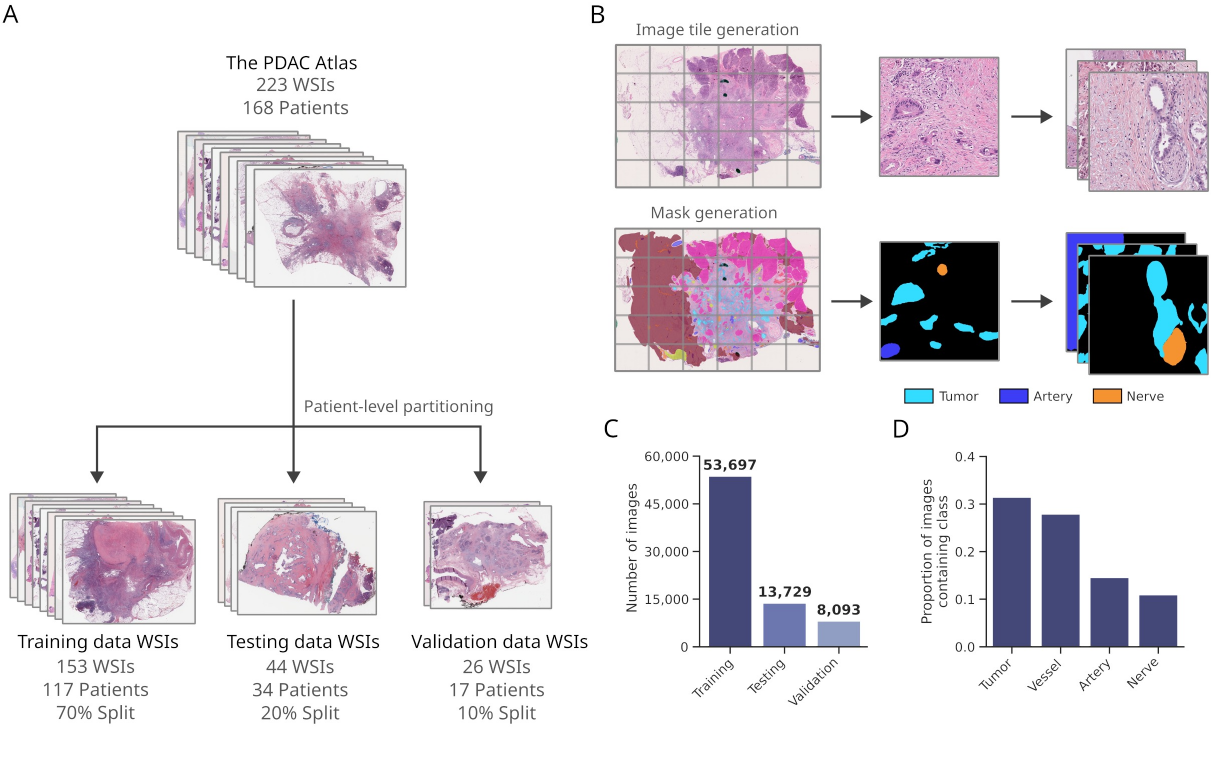}
  \caption{Partitioning and development of a pre-tiled dataset for machine 
  learning benchmarking and algorithm development.
  \textbf{A.} The patient-level partitioning scheme for all 223 slides in DHCP. 
  \textbf{B.} Visualization of the tiling process used to generate samples from
  WSIs and segmentation masks. \textbf{C.} Bar plot showing the number of samples in 
  the
  training, testing, and validation datasets after tiling. \textbf{D.} Bar plot showing the proportions
  of samples containing each structure class in the training dataset.}
  \label{fig:benchmark}
  \vspace{-4mm}
\end{figure*}

Our dataset has been preprocessed into standardized input and output formats to facilitate model training and evaluation. As illustrated in Figure~\ref{fig:benchmark}, the collected $223$ cases were partitioned at the patient level into training, validation, and test sets with a ratio of $70\%$ : $10\%$ : $20\%$ (Figure~\ref{fig:benchmark}A). Afterward, each annotated whole-slide image was divided into non-overlapping tiles of size $1024 \times 1024$ pixels, resulting in a total of $N = 75{,}519$ image tiles. All tiles are extracted at a uniform ${\sim}0.5$ microns per pixel (mpp); both cohorts were standardized to this resolution before tiling (Appendix~A).  The WSI-level annotation covers eight structure classes: tumor (1), artery (2), vessel (3; vein, lymphatic, or indeterminable vessel), nerve (4), lymphoid aggregates (5), normal pancreas (6), ductal epithelium (7; pancreatic ducts, duodenum, or other), and adipose tissue (8), with 0 denoting background (Figure~\ref{fig:benchmark}B). Class prevalence at the image level is shown in Figure~\ref{fig:benchmark}D. For the benchmark in this paper, each tile is paired with a segmentation mask $Y \in \{0, 1, 2, 3, 4\}^{1024 \times 1024}$ rasterized for the four clinically prioritized classes (Section~\ref{sec:exp}); tile-level masks for the remaining classes will be included in the public release. Note that the remaining structures are still present in the tiles as background; distinguishing benign ductal epithelium or normal pancreas from well-differentiated tumor glands therefore remains part of the task, and such confusions are penalized as tumor false positives. Overall, the dataset was generated from $144{,}474$ annotations for 223 WSIs, highlighting the complexity and diversity of the histopathology images in our dataset.

\section{Experiments}
\label{sec:exp}
Among the eight annotated structure classes, our benchmark focuses on four: tumor, artery, vessel, and nerve. These structures are of primary interest in current clinical research on PDAC: vascular involvement determines resectability, perineural invasion is a key prognostic marker, and viable tumor burden underpins the assessment of treatment response. Automated segmentation of these categories is therefore the most immediately actionable. The remaining annotated classes are released with DHCP to support broader future benchmarks. Training details and reproducibility
information are provided in our Appendix B.

\begin{table*}[!t]
\small
\centering
\begin{tabular}{llccccc}
\toprule
Model & Class & Dice $\uparrow$ &  IoU $\uparrow$ & Precision $\uparrow$ & Recall $\uparrow$ & Avg Dice \\
\midrule
\multirow{4}{*}{U-Net}
 & Tumor   & 0.7357 & 0.6338 & 0.8064 & 0.7572 & \multirow{4}{*}{0.6150} \\
 & Artery  & 0.5593 & 0.4962 & 0.8681 & 0.5542 &  \\
 & Vessel  & 0.5151 & 0.4311 & 0.8323 & 0.5048 &  \\
 & Nerve   & 0.6497 & 0.5831 & 0.8864 & 0.6627 &  \\
\midrule
\multirow{4}{*}{DeepLabV3+}
 & Tumor   & 0.7414 & 0.6485 & 0.8210 & 0.7703 & \multirow{4}{*}{0.6050} \\
 & Artery  & 0.5362 & 0.4874 & 0.8951 & 0.5441 &  \\
 & Vessel  & 0.5147 & 0.4313 & 0.8393 & 0.4996 &  \\
 & Nerve   & 0.6275 & 0.5660 & 0.8986 & 0.6358 &  \\
\midrule
\multirow{4}{*}{SegFormer}
 & Tumor   & 0.7985 & 0.7112 & 0.8235 & 0.8359 & \multirow{4}{*}{0.7088} \\
 & Artery  & 0.6209 & 0.5677 & 0.8649 & 0.6279 &  \\
 & Vessel  & 0.6628 & 0.5609 & 0.7223 & 0.6961 &  \\
 & Nerve   & 0.7529 & 0.6762 & 0.8705 & 0.7609 &  \\
\midrule
\multirow{4}{*}{SwinUNet}
 & Tumor   & 0.7704 & 0.6811 & 0.8370 & 0.7901 & \multirow{4}{*}{0.6880} \\
 & Artery  & 0.6306 & 0.5748 & 0.8510 & 0.6499 &  \\
 & Vessel  & 0.6419 & 0.5402 & 0.7245 & 0.6700 &  \\
 & Nerve   & 0.7090 & 0.6397 & 0.8642 & 0.7370 &  \\
 \midrule
\multirow{4}{*}{\makecell{PathSegmentor \\ (zero-shot)}}
 & Tumor   & 0.4833 & 0.3948 & 0.9022 & 0.4283 & \multirow{4}{*}{0.1967} \\
 & Artery  & 0.1502 & 0.1197 & 0.7437 & 0.1646 &  \\
 & Vessel  & 0.1423 & 0.1056 & 0.7309 & 0.1433 &  \\
 & Nerve   & 0.0110 & 0.0081 & 0.7876 & 0.0199 &  \\
\midrule
\multirow{4}{*}{\makecell{PathSegmentor \\ (fine-tune)}}
 & Tumor   & 0.7901 & 0.7109 & 0.8648 & 0.8093 & \multirow{4}{*}{0.7012} \\
 & Artery  & 0.5802 & 0.5328 & 0.8731 & 0.5871 &  \\
 & Vessel  & 0.6647 & 0.5699 & 0.7659 & 0.6823 &  \\
 & Nerve   & 0.7697 & 0.6995 & 0.8584 & 0.7938 &  \\
\midrule
\multirow{4}{*}{\makecell{MedSAM2 \\ (Prompt-Free)}}
 & Tumor   & 0.7830 & 0.6934 & 0.8533 & 0.7794 & \multirow{4}{*}{0.7259} \\
 & Artery  & 0.7058 & 0.6481 & 0.8503 & 0.7174 &  \\
 & Vessel  & 0.6498 & 0.5485 & 0.7416 & 0.6504 &  \\
 & Nerve   & 0.7651 & 0.6896 & 0.8295 & 0.7883 &  \\
\midrule
\multirow{4}{*}{\makecell{MedSAM2 \\ (Point-Prompt)}}
 & Tumor   & 0.8548 & 0.7690 & 0.8635 & 0.8830 & \multirow{4}{*}{0.8424} \\
 & Artery  & 0.8683 & 0.8035 & 0.9066 & 0.8832 &  \\
 & Vessel  & 0.7919 & 0.6830 & 0.8425 & 0.8035 &  \\
 & Nerve   & 0.8546 & 0.7733 & 0.8646 & 0.8941 &  \\
\bottomrule
\end{tabular}
\caption{Segmentation performance of different models across four anatomical
structures. Dice score is equivalent to the F1 score. Avg Dice denotes the
macro-average Dice score over all four classes.}
\label{tab:segmentation}
\vspace{-4mm}
\end{table*}

\begin{table*}[!t]
\centering
\small
\setlength{\tabcolsep}{4pt}

\begin{tabular}{ll ccccc ccccc}
\toprule
& & \multicolumn{5}{c}{CPTAC-PDA $\rightarrow$ Cohort UTSW} & \multicolumn{5}{c}{Cohort UTSW $\rightarrow$ CPTAC-PDA} \\
\cmidrule(lr){3-7}\cmidrule(lr){8-12}
Model & Class & In-dom. & Dice $\uparrow$ & IoU $\uparrow$ & Prec. $\uparrow$ & Rec. $\uparrow$ & In-dom. & Dice $\uparrow$ & IoU $\uparrow$ & Prec. $\uparrow$ & Rec. $\uparrow$ \\
\midrule
\multirow{4}{*}{U-Net} & Tumor & 0.6614 & 0.7313 & 0.6414 & 0.7964 & 0.7706 & 0.7510 & 0.6499 & 0.5398 & 0.8634 & 0.6019 \\
 & Artery & 0.6337 & 0.4864 & 0.3834 & 0.6635 & 0.5446 & 0.4659 & 0.4277 & 0.3576 & 0.7844 & 0.4186 \\
 & Vessel & 0.6165 & 0.3801 & 0.2824 & 0.4928 & 0.4630 & 0.1914 & 0.2661 & 0.2041 & 0.6774 & 0.2653 \\
 & Nerve & 0.7302 & 0.5891 & 0.4932 & 0.6847 & 0.6741 & 0.5281 & 0.5522 & 0.4696 & 0.8112 & 0.5413 \\
\midrule
\multirow{4}{*}{DeepLabV3+} & Tumor & 0.6699 & 0.7101 & 0.6254 & 0.8641 & 0.7040 & 0.7430 & 0.6102 & 0.5105 & 0.8594 & 0.5811 \\
 & Artery & 0.6689 & 0.5144 & 0.4247 & 0.7418 & 0.5359 & 0.5385 & 0.3896 & 0.3310 & 0.8756 & 0.3678 \\
 & Vessel & 0.6223 & 0.3699 & 0.2742 & 0.5118 & 0.4543 & 0.1999 & 0.2500 & 0.1913 & 0.6796 & 0.2276 \\
 & Nerve & 0.7320 & 0.5908 & 0.5030 & 0.6849 & 0.6881 & 0.5949 & 0.4908 & 0.4146 & 0.8530 & 0.4700 \\
\midrule
\multirow{4}{*}{SegFormer} & Tumor & 0.7148 & 0.7408 & 0.6628 & 0.8566 & 0.7488 & 0.7320 & 0.6555 & 0.5619 & 0.8806 & 0.6179 \\
 & Artery & 0.6906 & 0.6065 & 0.5403 & 0.8374 & 0.6178 & 0.5870 & 0.4888 & 0.4271 & 0.8446 & 0.4655 \\
 & Vessel & 0.6535 & 0.3691 & 0.2929 & 0.7100 & 0.3888 & 0.1837 & 0.2843 & 0.2207 & 0.6749 & 0.2537 \\
 & Nerve & 0.7644 & 0.5966 & 0.5272 & 0.8747 & 0.5999 & 0.6284 & 0.6202 & 0.5332 & 0.8601 & 0.5955 \\
\midrule
\multirow{4}{*}{SwinUNet} & Tumor & 0.6820 & 0.7619 & 0.6853 & 0.8333 & 0.8034 & 0.7838 & 0.6116 & 0.5171 & 0.8946 & 0.5645 \\
 & Artery & 0.7027 & 0.5624 & 0.5055 & 0.8681 & 0.5773 & 0.5184 & 0.4489 & 0.3937 & 0.8331 & 0.4430 \\
 & Vessel & 0.6589 & 0.4379 & 0.3322 & 0.5271 & 0.6033 & 0.2191 & 0.3264 & 0.2558 & 0.6460 & 0.3127 \\
 & Nerve & 0.7448 & 0.5612 & 0.4926 & 0.8602 & 0.5674 & 0.5561 & 0.5718 & 0.4956 & 0.8673 & 0.5717 \\
\midrule
\multirow{4}{*}{\shortstack[l]{PathSegmentor}} & Tumor & 0.7312 & 0.5430 & 0.4844 & 0.8265 & 0.5653 & 0.5616 & 0.6935 & 0.6135 & 0.9076 & 0.6715 \\
 & Artery & 0.5913 & 0.6482 & 0.5796 & 0.7254 & 0.7131 & 0.6785 & 0.5199 & 0.4703 & 0.8891 & 0.5108 \\
 & Vessel & 0.6741 & 0.4973 & 0.4035 & 0.5905 & 0.5637 & 0.3654 & 0.3710 & 0.3053 & 0.7454 & 0.3582 \\
 & Nerve & 0.7707 & 0.6266 & 0.5578 & 0.7908 & 0.6707 & 0.6572 & 0.6209 & 0.5497 & 0.8894 & 0.6079 \\
\midrule
\multirow{4}{*}{\shortstack[l]{MedSAM2\\(Point-Prompt)}} & Tumor & 0.8414 & 0.8563 & 0.7779 & 0.8587 & 0.8994 & 0.8388 & 0.7970 & 0.6947 & 0.8725 & 0.7856 \\
 & Artery & 0.8627 & 0.8361 & 0.7587 & 0.8601 & 0.8815 & 0.8061 & 0.8020 & 0.7114 & 0.8661 & 0.8182 \\
 & Vessel & 0.7892 & 0.7258 & 0.6032 & 0.7481 & 0.8037 & 0.7471 & 0.6958 & 0.5702 & 0.7825 & 0.7251 \\
 & Nerve & 0.8514 & 0.8134 & 0.7210 & 0.8091 & 0.8936 & 0.8167 & 0.7787 & 0.6809 & 0.8162 & 0.8287 \\
\bottomrule
\end{tabular}
\caption{\textbf{Cross-cohort generalisation on PDAC whole-slide images.} Each model is trained on one cohort and evaluated on every tile of the other; no target-cohort slide is seen during training. \emph{In-dom.}: Dice of the same architecture trained \emph{within} the target cohort, evaluated on its validation split.}
\label{tab:cross_cohort}
\vspace{-4mm}
\end{table*}

\subsection{Candidate methods}
We benchmark DHCP with a diverse set of representative segmentation models, spanning CNN-based, Transformer-based, and foundation-model approaches with widely used, well-maintained implementations. The details of the segmentation models are the following: 

\begin{itemize}
\item \textbf{U-Net:} As a widely adopted segmentation model, U-Net serves as a standard reference baseline. U-Net follows an encoder–decoder architecture with skip connections to preserve spatial details. In our implementation, we use ResNet-50 as the encoder and initialize it with ImageNet-pretrained weights.

\item \textbf{DeepLabV3+:} A SoTA CNN-based segmentation architecture that employs dilated convolutions and an Atrous Spatial Pyramid Pooling (ASPP) module to capture multi-scale contextual information. In our implementation, we adopt ResNet-50 as the backbone and initialize it with ImageNet-pretrained weights.

\item \textbf{SegFormer:} A Transformer-based segmentation model adopts a hierarchical architecture that combines a Transformer encoder for extracting multi-scale features with a lightweight multilayer perceptron (MLP) decoder. The model is pretrained on ADE20K~\citep{Zhou_2017_CVPR}. For our task, we modify the final mask prediction (output) layer to match the required output format. 

\item \textbf{SwinUNet:} A Transformer-based segmentation architecture with a Swin Transformer backbone. Swin is a hierarchical vision transformer that computes representations using shifted window-based self-attention. The model is initialized with ImageNet-pretrained weights.  

\item \textbf{PathSegmentor:} A text-prompted pathology segmentation foundation model~\cite{chen2026segment} trained on the PathSeg dataset, a curated collection of 275{,}200 image--mask--label triples from 21 public datasets. It segments a target category given a descriptive text prompt. We evaluate both the released weights (\emph{zero-shot}) and a version fine-tuned on our training split with one
fixed prompt per class.

\item \textbf{MedSAM2:} A medical adaptation of Segment Anything Model~2 (SAM2)~\citep{SAM2,sam} that retains its promptable architecture but is pretrained on large-scale medical images. We use the Base configuration, fine-tuned on our training split, and evaluate two settings: a \emph{no-prompt} variant with a multi-class decoder, and a \emph{point-prompt} variant that receives two foreground points per class, randomly sampled from the ground-truth mask at both training and test time (no negative points; see Appendix Table S2 for other point counts).
\end{itemize}

\subsection{Results}
Table~\ref{tab:segmentation} summarizes the segmentation performance of different state-of-the-art models on our dataset across four anatomical structures, including Tumor, Artery, Vessel, and Nerve. We report Dice, IoU, Precision, Recall, and average Dice over the four classes. Overall, MedSAM2 with point prompts, which serves as an interactive upper bound since its prompts are derived from the ground truth, achieves the
best performance across all four classes. In particular, MedSAM2 with point prompts obtains the highest Dice scores for Tumor (0.8548), Artery (0.8683), Vessel (0.7919), and Nerve (0.8546), as well as the best average Dice score (0.8424),
suggesting that the positive point prompts effectively guide the model toward the target region. Among the automatic models, performance varies across architectures. SegFormer achieves the best Tumor Dice (0.7985) among conventional automatic methods, while MedSAM2 (No-Prompt) obtains the best overall average Dice (0.7259). The fine-tuned PathSegmentor reaches a comparable average Dice (0.7012) and the highest Nerve Dice (0.7697) among conventional and foundation automatic models, whereas its zero-shot variant (0.1967) illustrates the gap between off-the-shelf foundation models and in-domain training.

We note that the ground-truth masks were produced with model assistance (Section~\ref{sec:hitl}), which raises the question of whether architectures used in the annotation pipeline are favored at evaluation. The results argue against a strong effect: MedSAM2 (No-Prompt) and PathSegmentor, which share no architecture with the pipeline models and played no role in annotation, match or exceed SegFormer, while U-Net, which generated proposals in earlier pipeline stages, remains the weakest baseline. Architectural merit, rather than annotation provenance, is therefore the more parsimonious explanation for the observed ranking.

\subsection{Cross-Cohort Experiment}
Our benchmark includes two cohorts, the public CPTAC-PDA cohort and Cohort~UTSW, which enables cross-cohort evaluation: one cohort provides the
training and validation data (split at the patient level), and every tile of the other cohort is used for testing. For reference, the ``In-dom.''\ column
in Table~\ref{tab:cross_cohort} reports the per-class Dice of the same architecture trained \emph{within} the target cohort and evaluated on its validation split. As shown in Table~\ref{tab:cross_cohort}, the two directions are not symmetric, and the asymmetry is driven by the target cohort rather than the training data: in-domain models themselves only reach 0.48--0.57 macro Dice on CPTAC-PDA, compared with 0.66--0.71 on Cohort~UTSW, because the non-tumor classes of CPTAC-PDA are present at lower frequencies (see Appendix A, Table S1). Moreover,
cross-cohort transfer degrades all fully automatic models, but the pathology foundation model is the most robust: PathSegmentor shows the smallest gap
between the two transfer directions and attains the highest automatic score when CPTAC-PDA is the target. Finally, the point-prompted MedSAM2 largely
retains its accuracy under domain shift (0.81/0.77 macro Dice), indicating that a small amount of spatial guidance at test time absorbs much of the
cross-institutional variation.

\subsection{Visualization}

\begin{figure*}[!t]
  \centering
\includegraphics[width=.9\textwidth]{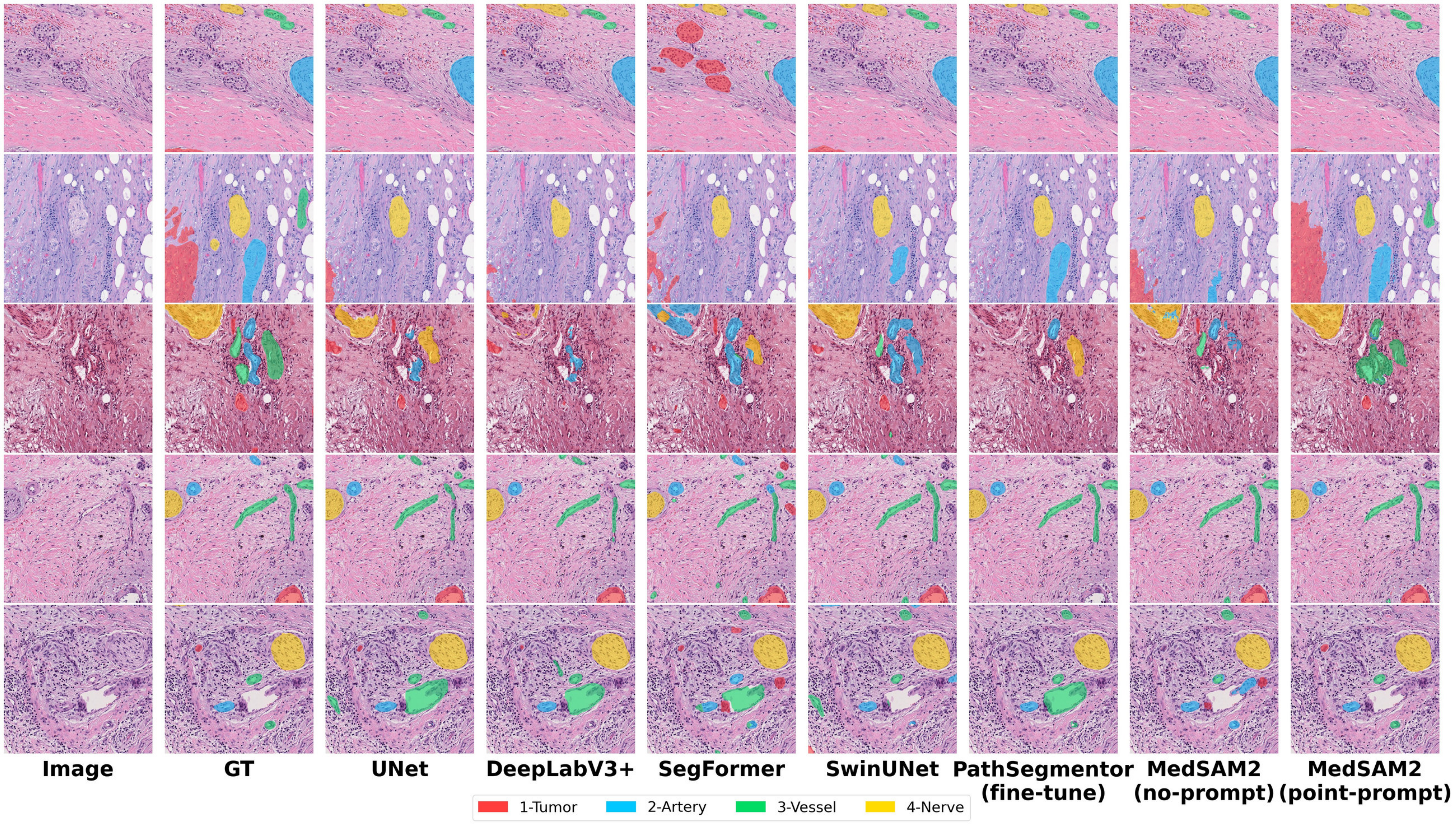}
  \caption{Visualization of segmentation results produced by different models. Each row shows a sample input image, its corresponding ground truth mask (GT), and the predicted segmentation masks from U-Net, DeepLabV3+, SegFormer, SwinUNet, PathSegmentor (fine-tune), MedSAM2 (no-prompt) and MedSAM2 (point-prompt).}
  \label{fig:visualization}
  \vspace{-4mm}
\end{figure*}

Figure~\ref{fig:visualization} presents qualitative multi-class segmentation results produced by different models. From left to right, we show the input image, the corresponding ground-truth mask, and the predictions from U-Net, DeepLabV3+, SegFormer, SwinUNet, PathSegmentor (fine-tune),MedSAM2 (no-prompt), and MedSAM2 (point-prompt). Overall, MedSAM2 (point-prompt) achieves the most accurate and visually consistent segmentation results among all compared methods. By incorporating point prompts as prior guidance, the model is better able to localize the target structures and generate more precise segmentation masks.
Across different classes, most models are able to segment the tumor region reasonably well, since this class is relatively larger and more visually distinguishable. In contrast, smaller and more challenging structures, such as vessels and nerves, are more difficult to delineate accurately, and several automatic segmentation models fail to recover these fine-grained regions. These visual results suggest that prompt guidance is particularly beneficial for challenging small-structure segmentation, where conventional automatic models often struggle.
\section{Conclusion and Limitations}
In our study, we presented DHCP, a pathologist-curated segmentation dataset for PDAC built from 223 WSIs across two cohorts, together with a human-in-the-loop annotation pipeline that makes exhaustive whole-slide labeling practical at this scale. In our benchmark, we trained and evaluated six representative segmentation models on DHCP dataset. The results highlight a clear gap between promptable medical foundation models and conventional automatic segmenters: prompt-based MedSAM2 outperform the automatic baseline. The pattern suggests that minimal interactive guidance is a practical way to close the remaining gap on small and narrow structures that fully automatic models tend to miss, and that DHCP is well positioned as a testbed for the next generation of pathology models.

The limitation of DHCP is that it covers a single disease (PDAC) and consists almost entirely of patients with localized, resectable disease, so generalization to other cancers and staining protocols is not guaranteed and should be studied on external cohorts. Our main benchmark reports metrics on four clinical-interest-based structural classes (tumor, artery, vessel, and nerve); additional categories, such as lymphoid aggregates, acinar/ductal/beta cells, adipose tissue, and normal epithelium are annotated and available in DHCP but not yet systematically benchmarked, and we leave a full multi-class evaluation to future work. The MedSAM2 prompt experiments sample points from ground-truth masks, which upper-bounds the quality of prompts a clinician would supply in practice; a prospective user study with pathologist-generated prompts is the natural next step.

In conclusion, by introducing DHCP as a large-scale, human-curated benchmark dataset, this work lays the groundwork for the development and rigorous evaluation of segmentation methods that can more effectively support translational and clinical applications in computational pathology.
\newpage
\section*{LLM Usage Statement}
We used a large language model (Claude, Anthropic) as a coding and writing
assistant throughout this work. Specifically, the LLM assisted in
(i)~writing and debugging the training, evaluation, and data-preparation
scripts used to run the benchmark experiments, under the authors'
specification of models, datasets, and hyperparameters; (ii)~editing and polishing the text of the paper, including grammar
correction. The research questions, dataset
curation and annotation, experimental design, and all scientific claims are
the authors' own. All reported numbers were produced and verified by the authors, and all LLM-generated text and code were
reviewed and are the responsibility of the authors. No generative AI tools
were used to create or alter any image data or annotations in the dataset.

{
    \small
    \bibliographystyle{ieeenat_fullname}
    \bibliography{main}
}
\clearpage
\maketitlesupplementary

\appendix
\etocdepthtag.toc{appendix}

\setcounter{figure}{0}\renewcommand{\thefigure}{S\arabic{figure}}
\setcounter{table}{0}\renewcommand{\thetable}{S\arabic{table}}
\setcounter{equation}{0}\renewcommand{\theequation}{S\arabic{equation}}

\section*{Appendix Contents}
\begingroup
\hypersetup{hidelinks}                   
\etocsettagdepth{main}{none}
\etocsettagdepth{appendix}{subsection}  
\etocsettocstyle{}{}
\tableofcontents
\endgroup

\section{Additional Dataset Details}
\label{sec:dataset_details}

\subsection{Ethics, Licensing, and Data Availability}
The CPTAC-PDA cohort is publicly available through The Cancer Imaging
Archive under its existing data-use terms. Cohort~UTSW was collected under an
IRB-approved protocol at the originating institution, with all slides and
metadata de-identified prior to annotation. Upon publication, we will publicly release
the complete DHCP dataset---including all Cohort~UTSW tiles, masks, patient-level splits, baseline models, and evaluation code under a research-use license.

\subsection{WSI Acquisition and Tile Extraction}
Whole-slide images from the two cohorts were digitized at different native
resolutions: the CPTAC-PDA slides were scanned at ${\sim}0.5$\,\textmu m per
pixel (mpp), whereas the Cohort~UTSW slides were scanned at ${\sim}0.25$\,mpp. To standardize the dataset, Cohort~UTSW slides were
downsampled by a factor of two during tile extraction, so that all released
$1024{\times}1024$ tiles share a common resolution of ${\sim}0.5$\,mpp
(a $512{\times}512$\,\textmu m field of view per tile, roughly equivalent to
$20\times$ magnification). Tiles were extracted without overlap. As a result,
no systematic scale difference exists between the two cohorts, although
Cohort~UTSW tiles are marginally smoother in texture owing to the anti-aliased
downsampling from their higher native resolution.

\subsection{Per-Cohort Composition}

\begin{table}[!h]
\centering\footnotesize
\setlength{\tabcolsep}{4pt}
\caption{Per-cohort composition of the released dataset. \emph{Tiles} is the
fraction of tiles whose ground truth contains the class; \emph{pixels} is the
class's fraction of total annotated pixel area.}
\label{tab:cohort_stats}
\begin{tabular}{l rr rr}
\toprule
& \multicolumn{2}{c}{CPTAC-PDA} & \multicolumn{2}{c}{Cohort UTSW} \\
\cmidrule(lr){2-3}\cmidrule(lr){4-5}
 & Tiles & Pixels & Tiles & Pixels \\
\midrule
Tumor  & 71.1\% & 13.02\% & 23.5\% & 3.55\% \\
Artery &  7.8\% &  0.74\% & 16.0\% & 2.72\% \\
Vessel &  6.1\% &  0.17\% & 33.3\% & 1.05\% \\
Nerve  &  4.5\% &  0.14\% & 12.0\% & 0.69\% \\
\midrule
Patients               & \multicolumn{2}{c}{118} & \multicolumn{2}{c}{50} \\
Slides                 & \multicolumn{2}{c}{173} & \multicolumn{2}{c}{50} \\
Tiles ($1024^2$)       & \multicolumn{2}{c}{15{,}511} & \multicolumn{2}{c}{60{,}008} \\
\bottomrule
\end{tabular}
\end{table}

Table~\ref{tab:cohort_stats} summarizes the composition of the two cohorts.
Although Cohort~UTSW comprises fewer patients than CPTAC-PDA (50 vs.\ 118), its
whole-slide images cover substantially larger tissue areas, yielding roughly $13\times$ more tiles per slide
(${\sim}1{,}200$ vs.\ ${\sim}90$) and about four times the total tile count
(60{,}008 vs.\ 15{,}511). Cohort~UTSW also provides much denser coverage of the
non-tumor classes: artery, vessel, and nerve appear in 12--33\% of its tiles,
versus only 4.5--7.8\% in CPTAC-PDA, and every Cohort~UTSW slide carries
annotations for all four classes, whereas in CPTAC-PDA nerve, vessel, and
artery annotations are present on only 100, 120, and 127 of the 173 slides,
respectively.

The two cohorts differ most visibly in tumor composition. CPTAC-PDA is
tumor-centric: 71.1\% of its tiles contain tumor, occupying 13.0\% of the
total pixel area. In Cohort~UTSW the overall tumor pixel share is much lower
(3.55\%), which is largely a dilution effect of exhaustively tiling the larger tissue regions---only
23.5\% of its tiles intersect tumor---rather than smaller tumors \emph{per
se}: within tumor-containing tiles, the mean tumor area is comparable between
cohorts (15.1\% vs.\ 18.3\% of the tile). The residual within-tile difference
is consistent with Cohort~UTSW being a neoadjuvant-treated cohort, in which
regressed tumor beds contain less contiguous viable tumor. These compositional
differences should be kept in mind when interpreting the cross-cohort results
in Table~\ref{tab:cross_cohort}: macro-averaged scores on CPTAC-PDA place
three quarters of their weight on classes annotated on fewer than 8\% of its
tiles.

\begin{table*}[!t]
\centering
\small
\setlength{\tabcolsep}{4pt}
\caption{Effect of the number of point prompts on Med-SAM2.
Dice and IoU (\%) are reported for each class. Avg denotes the macro-average Dice.}
\label{tab:medsam2_points}
\begin{tabular}{lccccccccc}
\toprule
\multirow{2}{*}{\#Points} & \multicolumn{4}{c}{Dice} & \multicolumn{4}{c}{IoU} & \multirow{2}{*}{Avg Dice} \\
\cmidrule(lr){2-5} \cmidrule(lr){6-9}
 & Tumor & Artery & Vessel & Nerve & Tumor & Artery & Vessel & Nerve &  \\
\midrule
0 & 0.7830 & 0.7058 & 0.6498 & 0.7651 & 0.6934 & 0.6491 & 0.5485 & 0.6896 & 0.7259 \\
1 & 0.8080 & 0.8238 & 0.7363 & 0.8049 & 0.7163 & 0.7590 & 0.6253 & 0.7197 & 0.7932 \\
2 & 0.8548 & 0.8683 & 0.7919 & 0.8546 & 0.7690 & 0.8035 & 0.6830 & 0.7733 & 0.8424 \\
3 & 0.8632 & 0.8813 & 0.8161 & 0.8628 & 0.7771 & 0.8199 & 0.7105 & 0.7817 & 0.8558 \\
5 & 0.8777 & 0.8981 & 0.8417 & 0.8761 & 0.7960 & 0.8384 & 0.7425 & 0.7980 & 0.8734 \\
\bottomrule
\end{tabular}
\end{table*}

\section{Model Implementation}
All models are trained on NVIDIA A100 (80\,GB) GPUs with the AdamW optimizer
(weight decay $0.01$), a constant learning rate, gradient-norm clipping at
$1.0$, and no data augmentation or stain normalization. Unless otherwise
noted, the training objective is the sum of a soft Dice loss and
binary cross-entropy, inputs are $1024{\times}1024$ tiles, and the checkpoint
with the highest macro-average validation Dice is selected for testing.

\begin{itemize}
  \item \textbf{U-Net.} ResNet-50 encoder (ImageNet-1k pretrained, from
  \texttt{segmentation\_models\_pytorch}) with a randomly initialized decoder.
  Input $1024{\times}1024$ with intensities scaled to $[0,1]$; batch size 48
  per GPU on 2 GPUs; learning rate $1{\times}10^{-4}$; mixed precision (FP16);
  trained for up to 50 epochs.

  \item \textbf{DeepLabV3+.} ResNet-50 encoder (ImageNet-1k pretrained) with
  ASPP decoder. Same input, normalization, and schedule as U-Net: batch size
  48 per GPU on 2 GPUs, learning rate $1{\times}10^{-4}$, mixed precision,
  up to 50 epochs.

    \item \textbf{SegFormer.} SegFormer-B5 initialized from the ADE20k
  checkpoint \path{nvidia/segformer-b5-finetuned-ade-640-640}, with the
  classification head re-initialized for four classes. Input $640{\times}640$ (its pre-training resolution) with ImageNet
  normalization; batch size 16 per GPU on 2 GPUs; learning rate $6{\times}10^{-5}$; mixed precision; up to 50 epochs.

  \item \textbf{SwinUNet.} Swin-Large encoder
  (\texttt{swin\_large\_patch4\_window12\_384}, ImageNet-22k pretrained and
  ImageNet-1k fine-tuned, from \texttt{timm}) paired with a randomly
  initialized U-Net-style convolutional decoder. Input $1024{\times}1024$
  with ImageNet normalization; batch size 8 per GPU on 2 GPUs; learning rate
  $1{\times}10^{-4}$; full precision (FP32), as FP16 training was unstable
  for this architecture; trained for 15 epochs.

  \item \textbf{PathSegmentor.} The official 450M-parameter SEEM-based model
  (FocalNet-Large backbone) pretrained on the PathSeg corpus. In the
  \emph{zero-shot} setting the released weights are evaluated directly with
  the closest in-vocabulary prompts. In the \emph{fine-tune} setting all
  parameters, including the language encoder, are updated with the official
  recipe: one fixed text prompt per class
  (``tissue-level \{class\} in pancreatic pathology''), input
  $1024{\times}1024$, batch size 1 per GPU on 4 GPUs, learning rate
  $1{\times}10^{-5}$ with the official warmup--multi-step schedule and
  grounding losses, FP16, trained for 10 epochs.

  \item \textbf{MedSAM2 (Prompt-Free).} SAM2 (Hiera-Base+ backbone,
  initialized from the official \texttt{sam2\_hiera\_base\_plus} weights)
  with a multi-class mask decoder and no test-time prompts. The image encoder
  and mask decoder are fine-tuned. Input $1024{\times}1024$; batch size 24
  per GPU on 2 GPUs; learning rate $1{\times}10^{-4}$; full precision;
  up to 50 epochs.

  \item \textbf{MedSAM2 (Point-Prompt).} Same SAM2 backbone and
  initialization; the prompt encoder is frozen while the image encoder and
  mask decoder are fine-tuned. During both training and testing, two
  foreground points per object are sampled from the ground-truth mask. The
  objective is $0.5\,\mathcal{L}_{\text{Dice}} + 0.5\,\mathcal{L}_{\text{BCE}}$.
  Input $1024{\times}1024$; batch size 24 per GPU on 2 GPUs; learning rate
  $5{\times}10^{-5}$; mixed precision; trained for 23 epochs.
\end{itemize}

\section{Point Prompt Experiment}

Table~\ref{tab:medsam2_points} summarizes the impact of the number of prompt points on MedSAM2 performance. Segmentation accuracy is evaluated using Dice score and IoU for different anatomical classes. We investigate four prompt settings, including 1, 2, 3, and 5 points. Relative to the no-prompt setting, introducing only a single point prompt already yields a notable performance gain. In particular, the average Dice score improves from 0.7259 to 0.7932, which corresponds to an increase of approximately $9.3\%$. Furthermore, performance improves steadily as the number of prompt points increases, demonstrating the benefit of additional interactive guidance. These findings indicate that, in real clinical practice, MedSAM2 can achieve strong segmentation performance with minimal user interaction, making point-based prompting a promising strategy for efficient and practical clinical deployment.

\section{More Visualization}
\label{sec:more_vis}

\begin{figure*}[p]
  \centering
  \includegraphics[width=\textwidth]{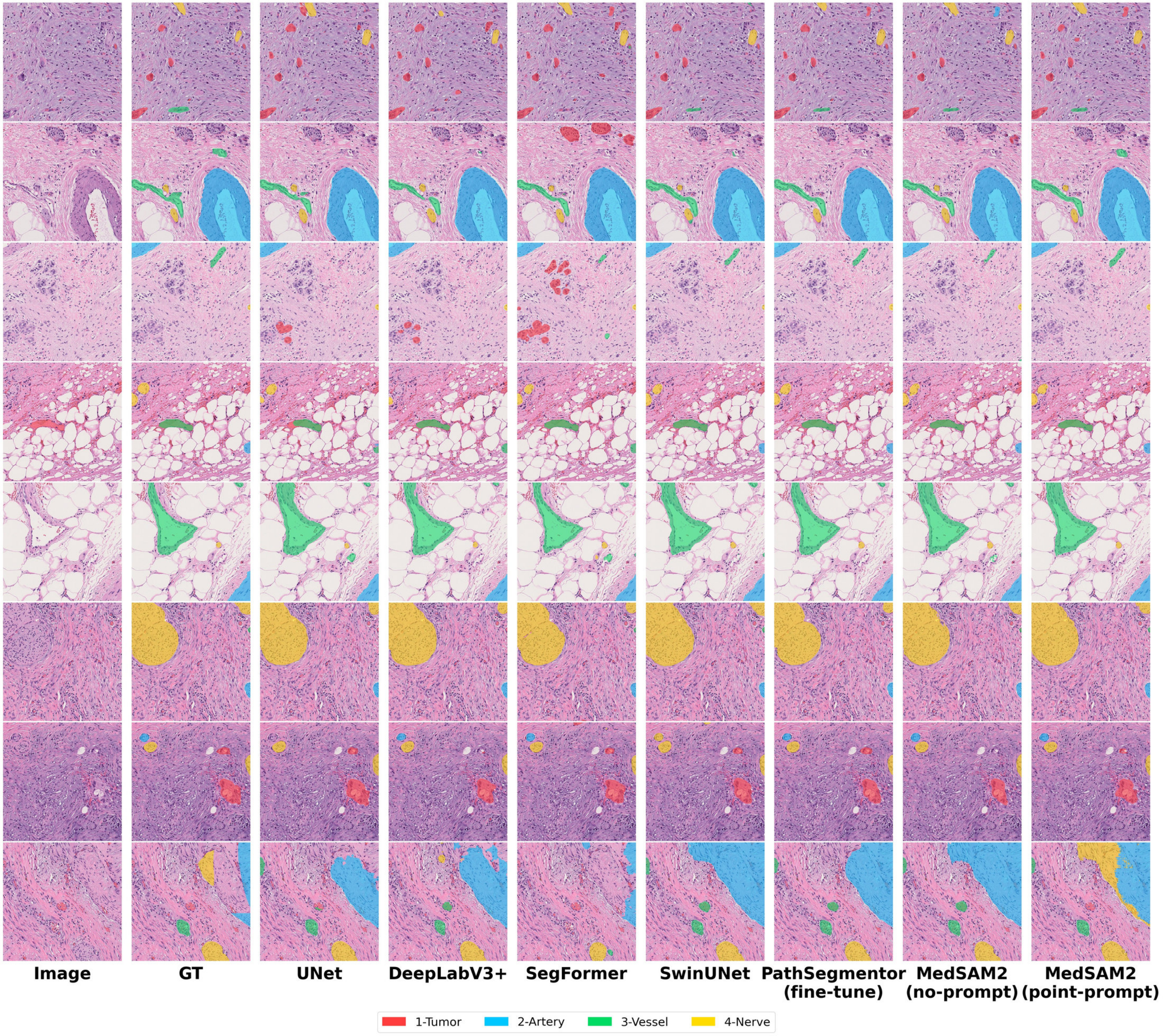}
  \caption{Qualitative results on test tiles whose ground truth contains
  \textbf{three} of the four target classes.}
  \label{fig:vis_3class}
\end{figure*}

\begin{figure*}[p]
  \centering
  \includegraphics[width=\textwidth]{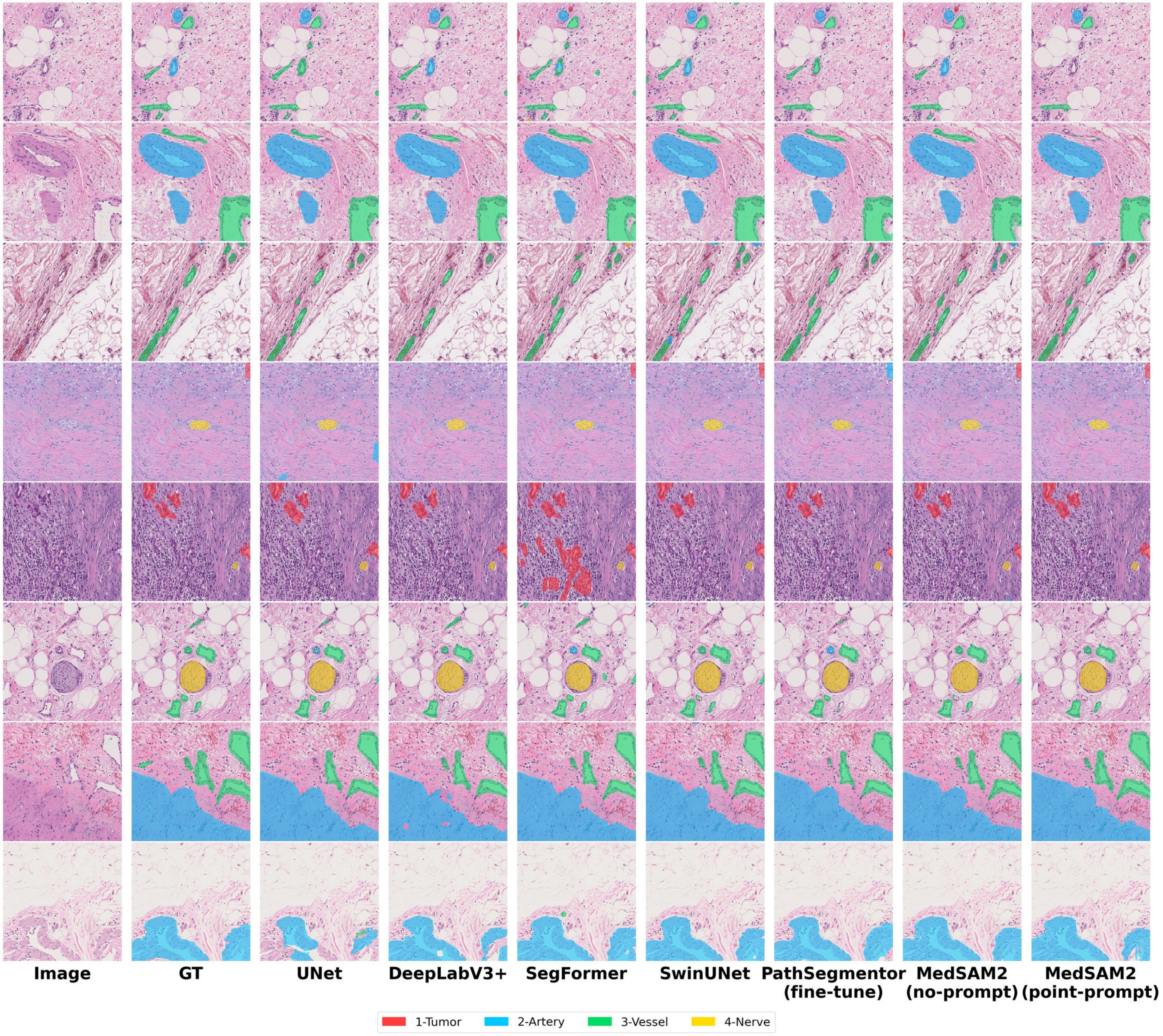}
  \caption{Qualitative results on test tiles whose ground truth contains
  \textbf{two} of the four target classes.}
  \label{fig:vis_2class}
\end{figure*}

\begin{figure*}[p]
  \centering
  \includegraphics[width=\textwidth]{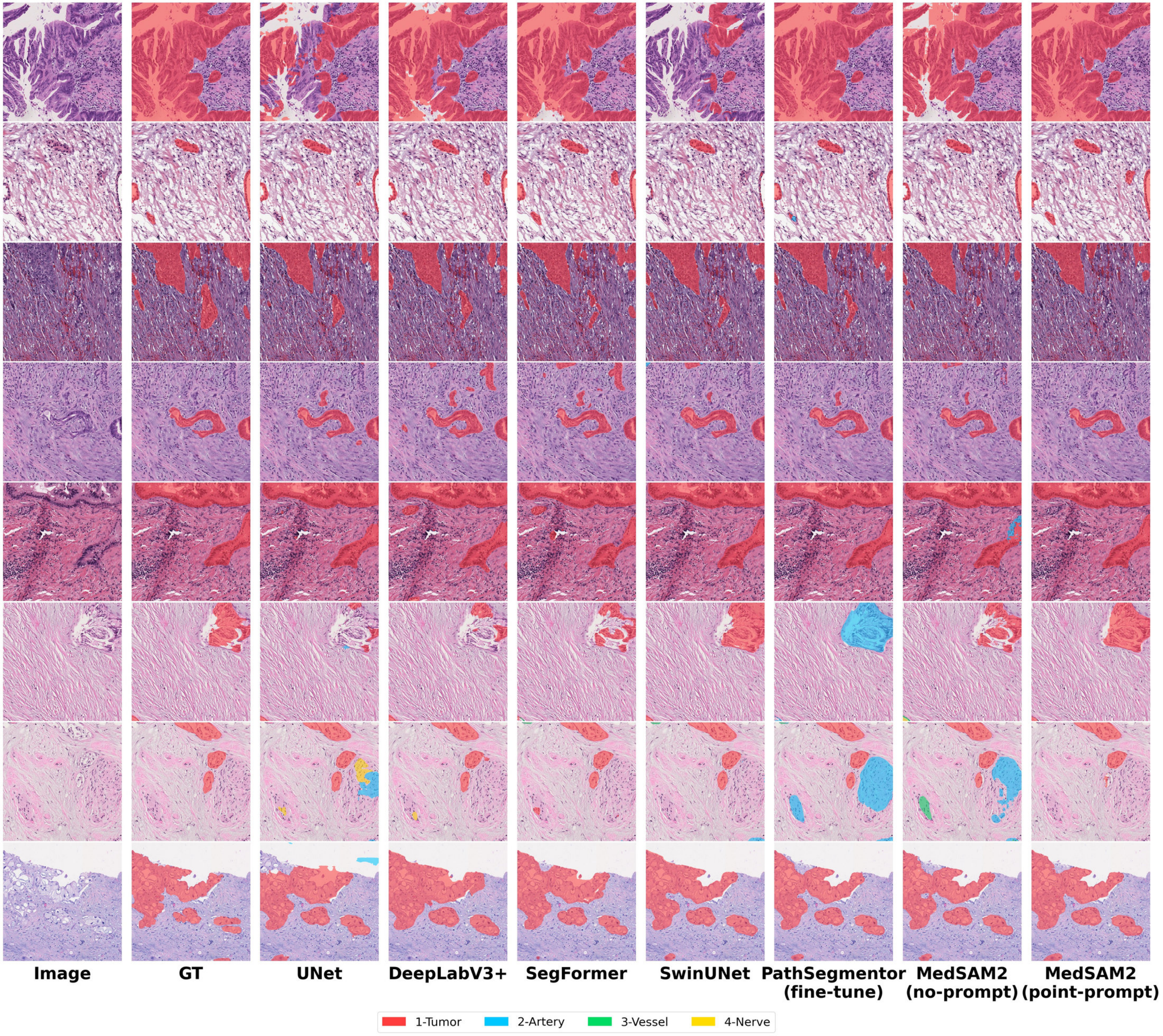}
  \caption{Qualitative results on test tiles containing \textbf{tumor} only.}
  \label{fig:vis_tumor}
\end{figure*}

\begin{figure*}[p]
  \centering
  \includegraphics[width=\textwidth]{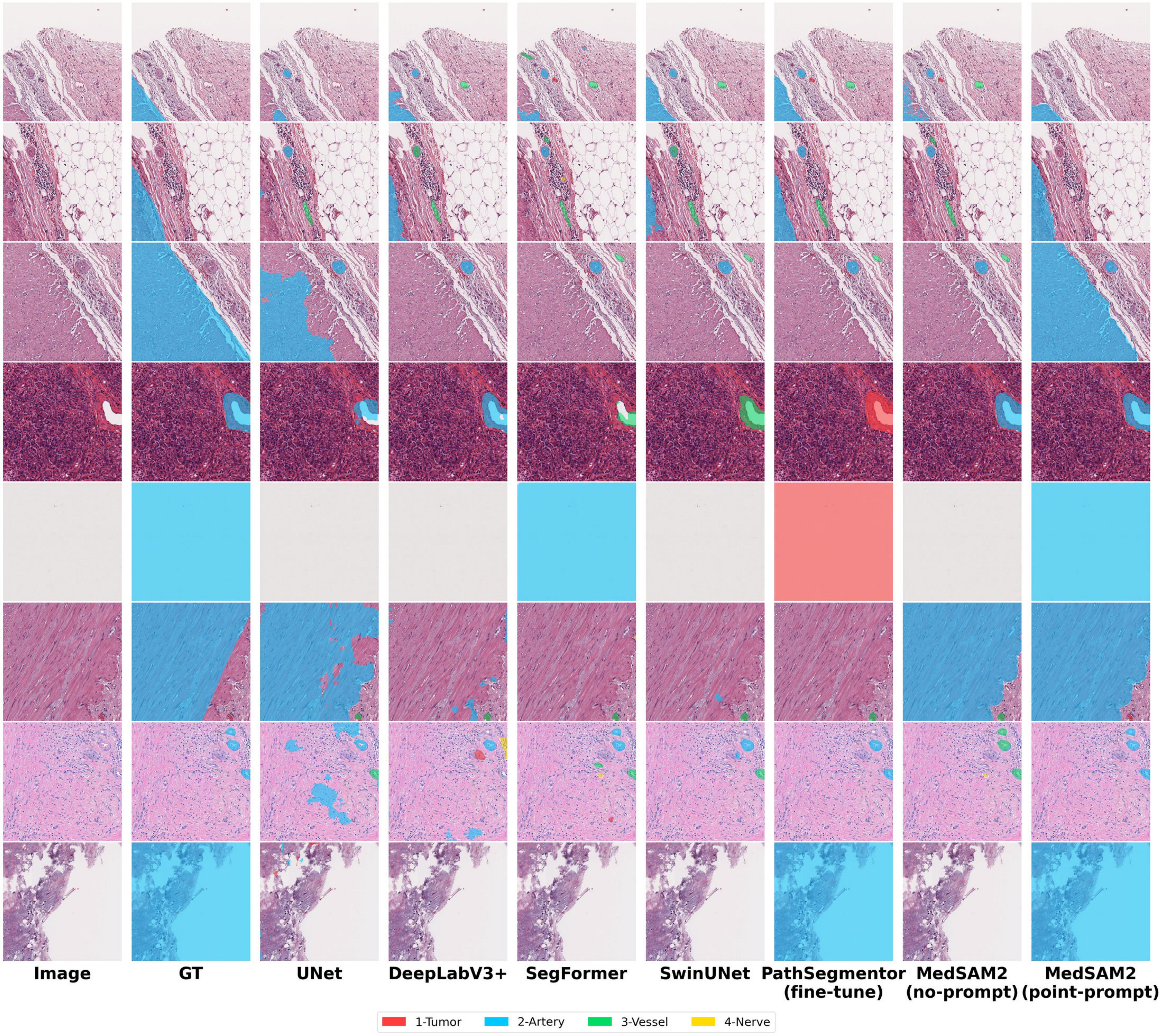}
  \caption{Qualitative results on test tiles containing \textbf{artery} only.}
  \label{fig:vis_artery}
\end{figure*}

\begin{figure*}[p]
  \centering
  \includegraphics[width=\textwidth]{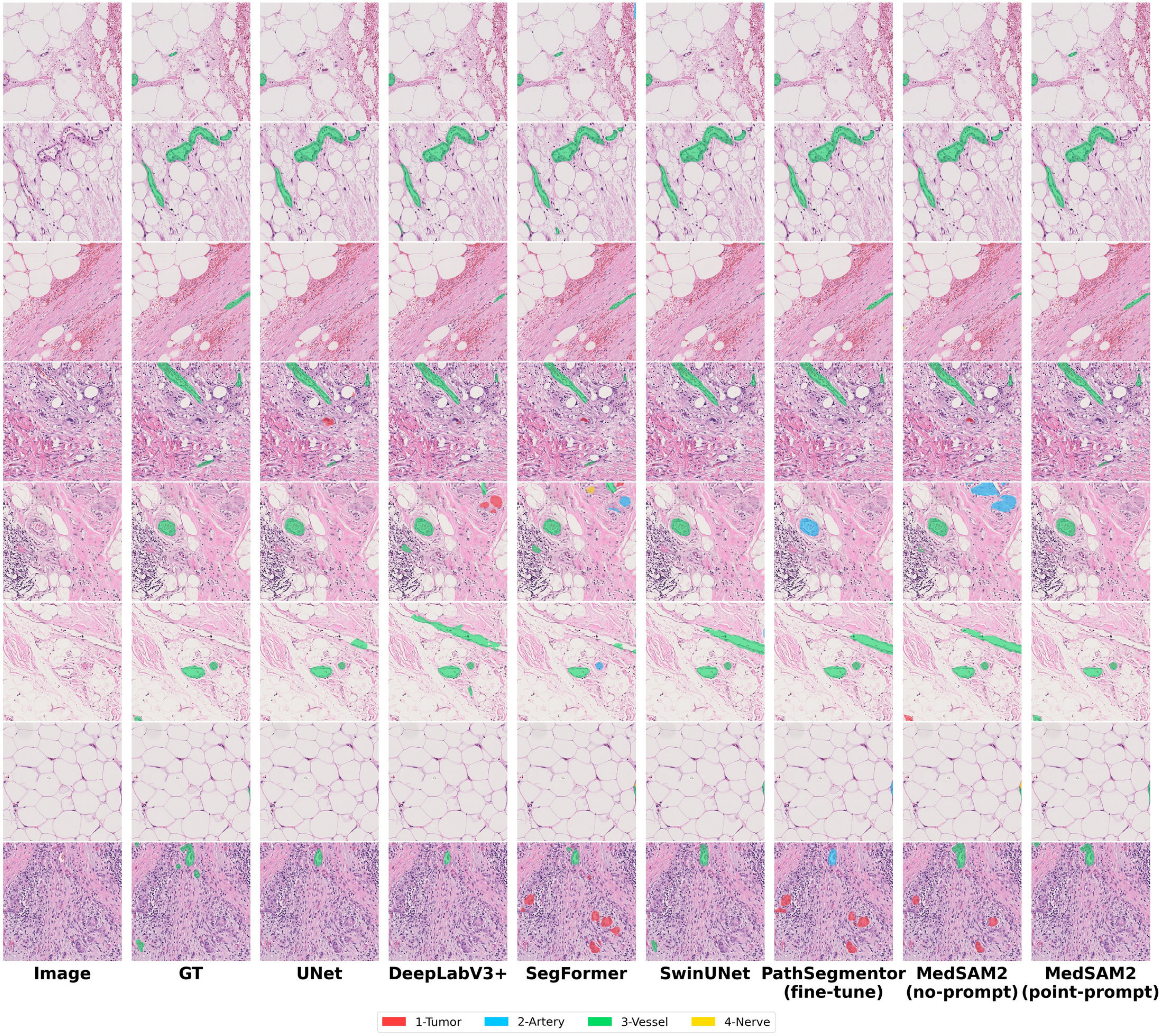}
  \caption{Qualitative results on test tiles containing \textbf{vessel} only.}
  \label{fig:vis_vessel}
\end{figure*}

\begin{figure*}[p]
  \centering
  \includegraphics[width=\textwidth]{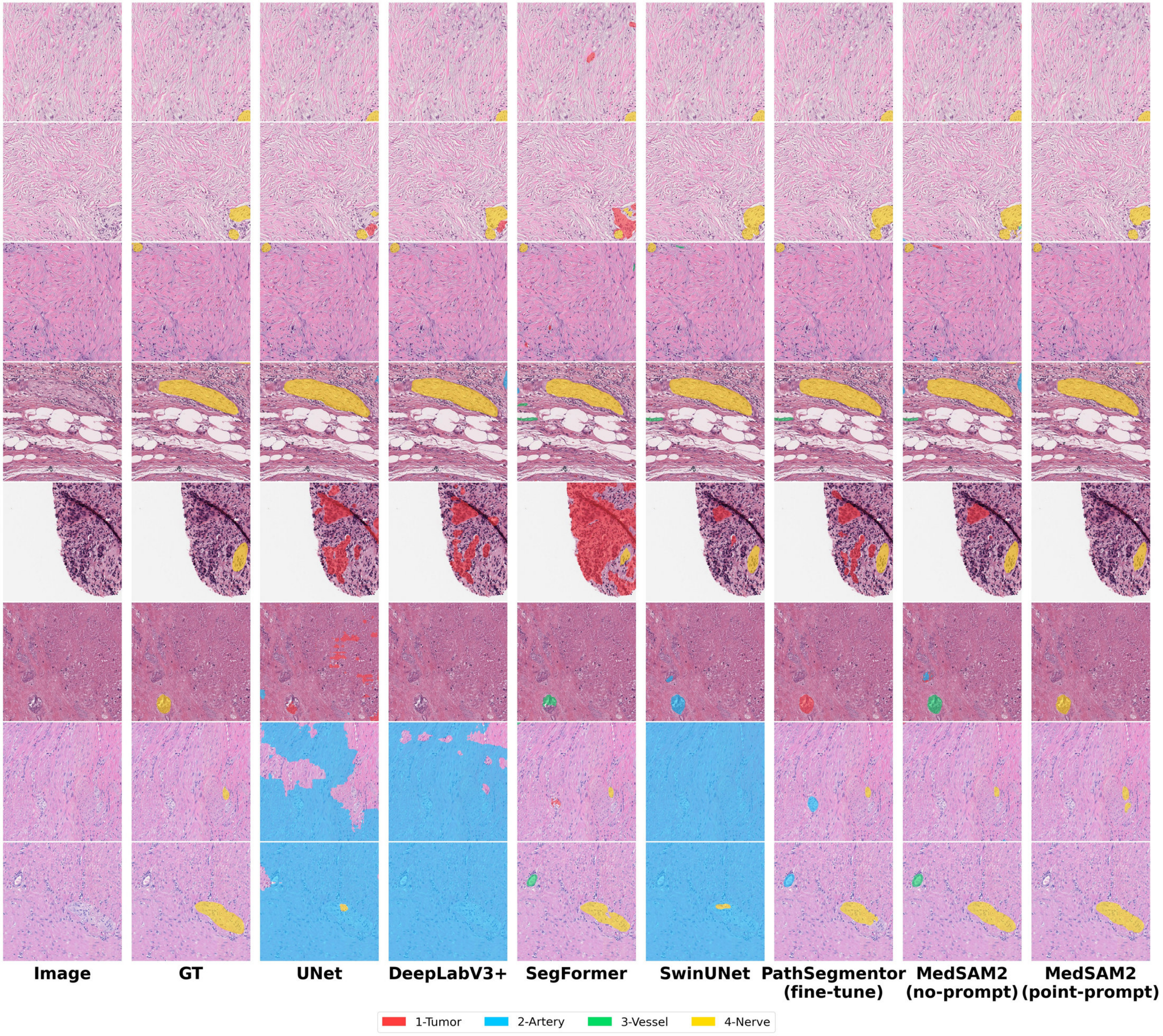}
  \caption{Qualitative results on test tiles containing \textbf{nerve} only.}
  \label{fig:vis_nerve}
\end{figure*}

Figures~\ref{fig:vis_3class}--\ref{fig:vis_nerve} provide additional
qualitative comparisons on the test split, grouped by ground-truth
composition: tiles containing three classes, two classes, and exactly one
class (tumor, artery, vessel, or nerve). Samples are drawn deterministically
(seed 42) from both cohorts.

\end{document}